\documentclass{article}

\usepackage{arxiv}
\usepackage{amsmath}
\usepackage{amssymb}
\usepackage{booktabs}
\usepackage{cite}
\usepackage{multirow}
\usepackage{graphicx}
\usepackage{algorithm}
\usepackage{algorithmic}
\usepackage{bm}
\usepackage{hyperref}
\usepackage{amsmath}
\usepackage{enumitem}
\usepackage{pifont}
\usepackage{graphicx}
\usepackage{booktabs}
\usepackage{multirow}
\usepackage{makecell}
\usepackage{threeparttable}
\newcommand{\cmark}{\ding{51}}
\newcommand{\xmark}{--}

\begin{document}


\title{UAMCoord: Spatiotemporal Reinforcement Learning for On-Demand Network-Level eVTOL Service Scheduling}


\author{
  Aoyu Pang$^{1}$, Maonan Wang$^{2}$, Chung Shue Chen$^{3}$, Zhiwei Yang$^{1}$, and Man-On Pun$^{1,}$\thanks{Corresponding author: Man-On Pun (e-mail: \texttt{simonpun@cuhk.edu.cn}).}\\[6pt]
  $^{1}$School of Science and Engineering, The Chinese University of Hong Kong, Shenzhen, China\\
  $^{2}$Department of Mechanical and Automation Engineering, The Chinese University of Hong Kong, Hong Kong SAR, China\\
  $^{3}$Nokia Bell Labs, Paris-Saclay, France
}
\maketitle


\begin{abstract}
On-demand urban air mobility requires the coordination of a limited fleet of electric vertical takeoff and landing (eVTOL) aircraft across competing origin–destination (OD) services under stochastic demand. Each dispatch serves current passengers while determining when and where the aircraft becomes available after route-dependent flight, turnaround, and charging operations, thus coupling immediate service with future network capacity. We formulate network-level eVTOL dispatching as a constrained intertemporal service-scheduling problem and propose UAMCoord, a structure-aware spatiotemporal reinforcement learning framework. UAMCoord constructs OD-aligned representations of heterogeneous demand, vertiport, and fleet states, uses selective state-space modeling to capture demand dynamics and delayed aircraft recovery, and converts learned service priorities into feasible dispatch decisions through action masking. Experiments on three- and five-vertiport networks under diverse spatiotemporal demand patterns show that UAMCoord achieves full service coverage and consistently reduces passenger delays compared with representative rule-based and learning-based methods. The results demonstrate that explicitly modeling the spatiotemporal effects of service activation enables effective network-level eVTOL coordination. The source code is available at \url{https://github.com/Traffic-Alpha/UAMCoord}.
\end{abstract}

\section{Introduction}
\label{sec:introduction}

\begin{figure}[t]
    \centering
    \includegraphics[width=0.5\linewidth]{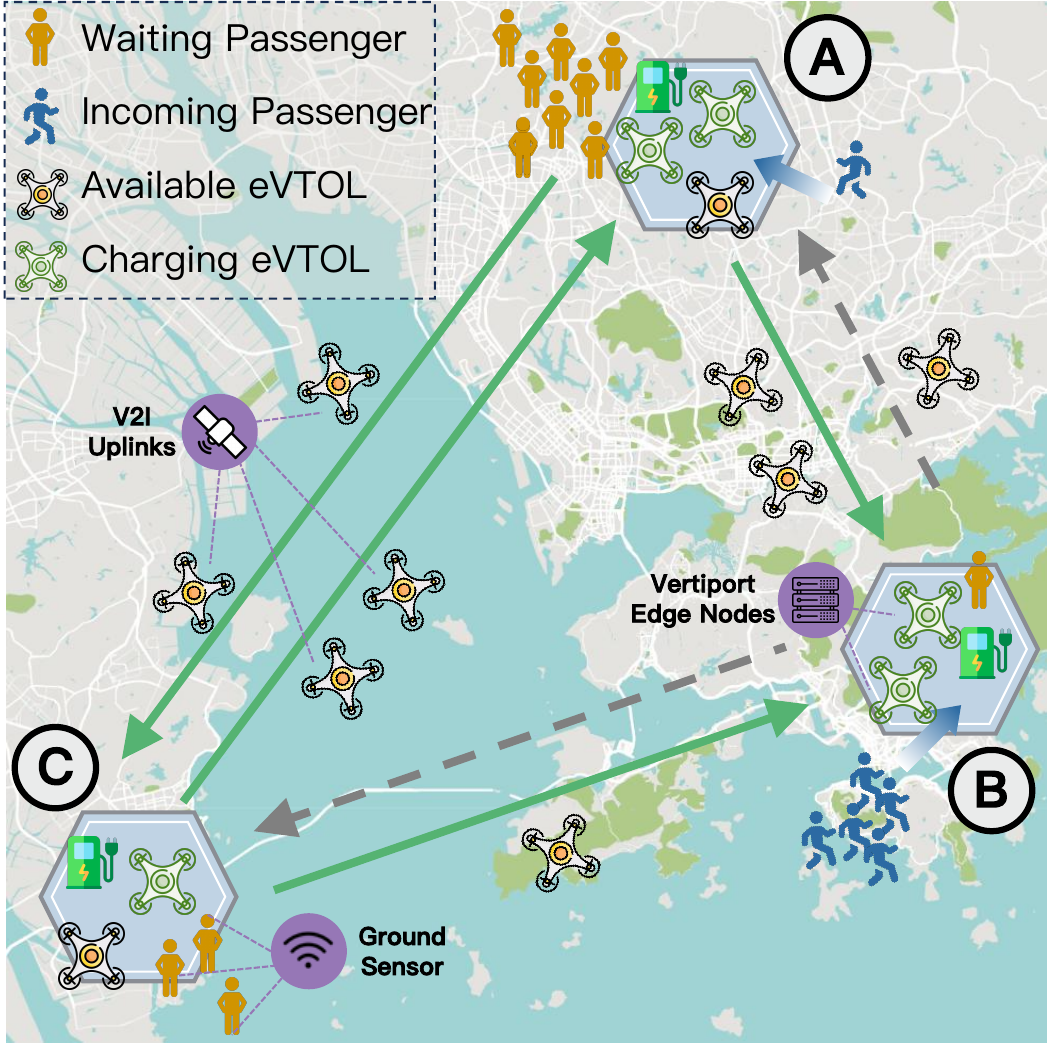}
    \caption{Illustration of the UAM scheduling problem with spatial-temporal demand imbalance across vertiports.}
    \label{fig:system_overview}
\end{figure}

Urban congestion is placing growing pressure on ground mobility systems and limiting efficient access across modern cities~\cite{CHEN2026104676}. Urban Air Mobility (UAM) has emerged as a potential complement to conventional transport by using urban airspace to provide rapid and on-demand passenger services~\cite{cohen2021urban, pons2022understanding}. As UAM evolves from individual flight demonstrations toward networked passenger operations, its operational challenges will extend beyond the safety and efficiency of individual aircraft. Future UAM systems will need to coordinate electric vertical take-off and landing (eVTOL) fleets across shared vertiport networks under stochastic and spatially imbalanced passenger demand~\cite{wang2025urban}.

A fundamental challenge in on-demand UAM operations is the dynamic coordination of limited eVTOL resources among competing origin--destination (OD) passenger services~\cite{11298455}. Unlike scheduled aviation systems in which flight missions are predefined, on-demand UAM requires continuous decisions on which OD services should be activated and when the corresponding eVTOLs should be dispatched~\cite{HAN2026104548}. At each decision epoch, the operator must allocate available aircraft and vertiport departure opportunities among multiple OD passenger queues. Activating an OD service therefore both allocates service capacity to its passenger queue and transfers an aircraft from the origin to the destination~\cite{wu2026aircraft}. Once dispatched, the aircraft remains unavailable throughout its route-dependent flight, turnaround, and, if necessary, charging, until it becomes dispatch-ready at the destination vertiport~\cite{wu2025integrating}. Consequently, each service decision reduces current passenger waiting while reshaping the future spatial distribution and availability of fleet resources. Effective UAM dispatching must therefore balance immediate passenger service with long-term network service capability. Fig.~\ref{fig:system_overview} illustrates these coupled interactions among OD demand, aircraft availability, and vertiport-level service decisions.

Existing transportation optimization problems share some characteristics with this setting but differ in their decision layers and operational structures~\cite{bertsimas1998air, shehadeh2021fleet}. Classical Air Traffic Flow Management (ATFM) and scheduled air transportation mainly optimize predefined flights by determining departure times, trajectories, or traffic flows under operational constraints~\cite{lulli2007european, bertsimas2011integer, roy2022flight}. In contrast, on-demand UAM introduces an upstream service scheduling decision: the operator must determine which OD passenger services to activate as requests arrive before deciding how the resulting flights are executed. Mobility-on-demand systems similarly involve dynamic vehicle assignment and fleet redistribution~\cite{liu2019framework, wollenstein2021routing,liu2022deep}. However, UAM operations combine OD-specific passenger queues with discrete vertiport networks, feasible air routes, vertiport departure constraints, and route-dependent, non-preemptive aircraft recovery cycles~\cite{zou2023imbalance}. This combination creates a service-level coordination structure in which current departures and future dispatch capacity are jointly coupled across the vertiport network.

Existing UAM studies related to fleet operations can be categorized according to the decision layer they address. At the strategic level, previous research has investigated eVTOL technology assessment, vertiport design, demand estimation, fleet sizing, and network planning~\cite{GARROW2021103377, schweiger2022urban, guerreiro2020capacity, song2021development}. At the operational level, trajectory optimization, terminal-area coordination, and resource-constrained scheduling have been studied to determine how accepted flights or service requests should be executed under operational constraints~\cite{tang2021automated, SHAO2021103385,8901431}. Recent learning-based methods have further explored graph representations and reinforcement learning (RL) for per-aircraft route and departure-slot assignment or sequential aircraft destination selection under time-varying operating conditions~\cite{xu2026intelligent, paul2024graph}. While these studies provide important foundations for adaptive UAM fleet management, their decision processes remain primarily aircraft- or request-centric. They do not explicitly coordinate competing OD passenger queues through network-wide service activation decisions that jointly determine immediate queue reduction and delayed fleet redistribution.

Addressing this gap requires a dynamic scheduling policy that jointly accounts for stochastic passenger demand and the delayed evolution of fleet availability. Such a policy must integrate heterogeneous information about OD queues, vertiport resources, and fleet availability; model interactions among services that compete for current aircraft or jointly influence future destination capacity; and anticipate delayed aircraft recovery after flight and ground operations. Optimization-based formulations, including MILP, can effectively address deterministic and small-scale fleet scheduling, but their application to on-demand network operations requires repeated reoptimization as passenger demand and fleet availability evolve~\cite{kim2019receding, han2026rolling}. The associated computational burden can grow rapidly with network size, planning horizon, and the number of demand scenarios, limiting their applicability at short decision intervals. Generic policy networks based on flat state representations do not explicitly encode these service-level, topological, and temporal dependencies. Moreover, the resulting decisions must remain executable under aircraft-availability and vertiport-level operational constraints.

Motivated by these challenges, we formulate network-level eVTOL dispatching as an intertemporal service scheduling problem. At each decision epoch, the operator determines which OD services should be activated at each vertiport, or whether dispatch should be deferred, according to the evolving network state. Unlike individual aircraft assignment problems that assign specific vehicles to predetermined tasks, the proposed formulation coordinates network-level service opportunities, with each activation jointly affecting passenger service at the origin and fleet availability at the destination after a route-dependent delay.

To support fast online coordination, we develop \textbf{UAMCoord}, a centralized, structure-aware spatiotemporal RL framework for network-level coordination in on-demand UAM systems. UAMCoord constructs service-aligned representations from OD demand, vertiport states, and fleet availability. Topology-aware aggregation models interactions among services that compete for current departure resources or contribute to future capacity at common destinations, while a temporal coordination module captures the delayed fleet evolution induced by flight and recovery processes. A feasibility-aware policy execution mechanism then converts learned service priorities into executable eVTOL dispatch decisions under vertiport-level operational constraints. Through these components, UAMCoord learns to coordinate immediate passenger-demand fulfillment with future network service capability. The main contributions of this paper are summarized as follows:

\begin{itemize}[leftmargin=*]
\item We formulate a network-level intertemporal eVTOL service scheduling problem for on-demand UAM systems. The formulation coordinates OD service activation under passenger-queue, aircraft-availability, and vertiport operational constraints, while explicitly capturing the delayed transfer of dispatch capacity across vertiports through route-dependent flight and recovery processes.

\item We propose \textbf{UAMCoord}, a structure-aware spatiotemporal RL framework tailored to the formulated scheduling problem. By integrating service-aligned representations, topology-aware interaction modeling, temporal fleet evolution encoding, and feasibility-aware policy execution, UAMCoord learns coordinated service priorities under stochastic demand and constrained fleet resources.

\item Extensive experiments and ablation studies under diverse demand scenarios demonstrate that UAMCoord consistently reduces passenger waiting and travel times compared with representative rule-based, heuristic, and learning-based dispatching methods, while maintaining operationally feasible decisions.
\end{itemize}

The remainder of this paper is organized as follows. Section~\ref{sec:related_work} reviews the related literature. Section~\ref{sec:system} describes the networked UAM system and formulates the network-level service scheduling problem. Section~\ref{sec:method} presents the proposed UAMCoord framework. Section~\ref{sec:experiments} reports the experimental results, and Section~\ref{sec:conclusion} concludes the paper.

\section{Related Work}
\label{sec:related_work}

\subsection{UAM Network Planning}

UAM research has evolved from early conceptual studies toward system-level transportation planning~\cite{hill2020uam}. Existing work has examined how network design, infrastructure deployment, fleet resources, and operational policies jointly influence service coverage, operating efficiency, and system reliability \cite{wang2023review, GARROW2021103377, jin2024integrated, kim2026robust}.These studies show that UAM performance depends on the coordinated design of transportation demand, physical infrastructure, and operational resources rather than on any single component in isolation.

Within this literature, vertiport planning has received particular attention because vertiport capacity is a primary determinant of network throughput and operational efficiency. Existing studies have investigated how pad capacity, parking and turnaround resources, and charging facilities affect passenger throughput, aircraft utilization, and operational delay \cite{kim2026robust,zhao2024strategic}. While these works provide important insights into infrastructure design and capacity planning, they mainly focus on strategic or aggregate decisions. The short-term interaction among stochastic passenger demand, aircraft movements, charging processes, and real-time fleet availability remains less systematically studied \cite{qu2023preliminary}.

\subsection{UAM Fleet Operations}
Fleet operation is a key factor that determines UAM service quality, operating cost, and system feasibility. Existing studies show that insufficient fleet capacity can lead to longer passenger waiting time, demand spillover, and unserved requests, while excessive fleet capacity may reduce aircraft utilization and increase operating costs~\cite{kotwicz2024fleet, cao2024fleet}. Simulation-based methods, such as discrete-event simulation, agent-based simulation, and event-driven UAM simulation platforms, have been widely used to evaluate system performance under different fleet sizes, demand levels, vertiport layouts, and operational strategies~\cite{onat2024evaluating, park2026aircraft}. These studies reveal a clear trade-off between service level and operating cost: increasing fleet size can improve service coverage and reduce waiting time, but it may also increase energy consumption, empty repositioning, and system cost.

Optimization-based methods further study fleet sizing, flight scheduling, route planning, empty repositioning, and charging strategies under practical constraints such as turnaround time, service time windows, aircraft availability, battery endurance, charging facilities, and demand uncertainty~\cite{chen2019integrated,roy2022flight,cao2024fleet}. Mixed-integer programming, network-flow models, robust optimization, and rolling-horizon optimization have provided useful tools for fleet planning and operational scheduling~\cite{jin2024integrated}. However, many existing studies still treat long-term fleet sizing, infrastructure planning, and real-time operation as separate problems. As a result, they provide limited support for online coordination, where stochastic demand, aircraft availability, state of charge, charging workload, repositioning decisions, and passenger service decisions are tightly coupled.

\subsection{Network-level UAM Coordination}
Beyond fleet sizing and schedule design, real-world UAM operations require continuous coordination among passenger requests, aircraft movements, charging operations, and energy-dependent vehicle availability~\cite{jin2024integrated}. Each dispatching decision not only serves current demand, but also changes future fleet distribution, charging workload, vehicle availability, and passenger waiting queues~\cite{guo2022joint, bennaceur2022passenger}. Therefore, UAM operation is naturally a constrained long-horizon sequential decision-making problem, rather than a set of independent assignment decisions~\cite{varnousfaderani2025deepdispatch}.

Recent studies have explored capacity-aware scheduling, online optimization, rolling-horizon control, and learning-based dispatching for UAM operations under time-varying demand and infrastructure-related constraints~\cite{ko2025demand}. For example, some scheduling models consider limited landing resources and uncertain travel times~\cite{wei2021scheduling}, while learning-based methods represent vertiport networks and aircraft states as dynamic graphs for online fleet scheduling~\cite{paul2024graph}. However, existing methods often simplify at least one key component, such as route-level dispatch feasibility, passenger waiting dynamics, charging workload, energy-dependent vehicle availability, or fleet redistribution. This limits their ability to coordinate passenger service and fleet movement at the network level. These limitations motivate a unified coordination framework that jointly models demand evolution, route-level eVTOL dispatching, fleet redistribution, charging operations, and energy-aware vehicle availability.

\subsection{Research Gap}

Despite substantial progress in UAM planning and operations, most existing studies take predefined flights, accepted passenger requests, or individual aircraft as their basic decision units. They therefore focus primarily on how a given flight or request should be assigned and executed, rather than jointly determining which competing OD services should be activated and how the resulting aircraft movements reshape fleet distribution across vertiports. Consequently, network-level service coordination under stochastic demand and limited fleet resources remains insufficiently explored.

OD service activation is both spatially and temporally coupled. Spatially, services sharing an origin compete for currently available aircraft and departure capacity, whereas services terminating at a common destination jointly shape the fleet capacity available there for future service. Temporally, each dispatched aircraft remains unavailable until completing its route-dependent flight and ground-recovery processes. To address these couplings, we formulate network-level eVTOL dispatching as a constrained spatiotemporal service scheduling problem and propose UAMCoord. It learns network-wide service priorities from evolving OD demand, vertiport resources, and the spatial distribution and temporal availability of the fleet, and converts them into feasible dispatch decisions that balance immediate passenger service with future network service capability.


\section{System Description and Problem Formulation}
\label{sec:system}

On-demand UAM dispatching is governed by the interaction between passenger demand flows and eVTOL fleet circulation over a vertiport network. Passenger requests enter the system as open OD flows, accumulate in route-specific queues, and leave the network once served. In contrast, eVTOL aircraft form a closed circulation flow: a dispatch removes an available aircraft from the origin vertiport, and the aircraft becomes available at the destination only after completing the associated flight, turnaround, and charging processes. The resulting route-dependent recovery cycle determines the timing and location at which dispatched aircraft return to the available fleet, creating delayed and spatially distributed fleet availability across the network. These two flows are coupled through route-level dispatch decisions, which simultaneously determine current passenger service and the future spatial availability of fleet resources. This coupling motivates a network-level formulation that jointly accounts for evolving OD demand and delayed aircraft recovery.

\subsection{Networked UAM Transportation System}

We consider an on-demand UAM system operated over a network of vertiports by a shared homogeneous fleet of eVTOL aircraft. The transportation network is represented as a directed graph
\begin{equation}
    \mathcal{G}=(\mathcal{V},\mathcal{E}),
    \label{eq:uam_graph}
\end{equation}
where $\mathcal{V}$ denotes the set of vertiports and $\mathcal{E}$ denotes the set of feasible directed
OD routes. Let $\mathcal{M}$ denote the eVTOL fleet and $K$ the passenger capacity of each aircraft.

The system operates over discrete decision epochs $t=0,1,\ldots,T-1$, each of duration $\Delta t$. At the
beginning of epoch $t$, $q_{ij}(t)$ denotes the number of passengers waiting for route $(i,j)\in\mathcal{E}$, while $\lambda_{ij}(t)$ denotes the new requests arriving during that
epoch. Aircraft are not permanently assigned to individual routes and can be dynamically dispatched according to the current network state.

At the service-scheduling resolution considered in this work, each
vertiport can initiate at most one departure during a decision epoch. This constraint represents the aggregate effect of pad operation and local-airspace separation requirements \cite{qu2023preliminary}. Accordingly, dispatch decisions are made at the vertiport level: each vertiport either remains idle or selects one outgoing route for departure.

Once an eVTOL is dispatched along route $(i,j)$, it becomes unavailable for further dispatch until the associated flight, turnaround, and charging processes are completed. Let $\ell_{ij}$ denote the route length. Under the effective constant-speed and linear energy-consumption models, together with a vertiport-dependent constant charging-rate model, the route flight time, energy consumption, and charging time can be modeled as:
\begin{equation}
\begin{aligned}
\tau_{ij}^{\mathrm{fly}}
&=
\frac{\ell_{ij}}{v^{\mathrm{fly}}},
\\
E_{ij}^{\mathrm{fly}}
&=
e^{\mathrm{fly}}\ell_{ij},
\\
\tau_{ij}^{\mathrm{ch}}
&=
\frac{E_{ij}^{\mathrm{fly}}}
     {r_{j}^{\mathrm{chg}}},
\end{aligned}
\label{eq:route_operation}
\end{equation}
where $v^{\mathrm{fly}}$ is the effective flight speed, $e^{\mathrm{fly}}$ is the energy consumption per unit distance, and $r_{j}^{\mathrm{chg}}>0$ is the effective charging rate at destination vertiport $j$. The vertiport-dependent rate captures heterogeneity in charging power and charging efficiency across the vertiport network.

A dispatch-ready aircraft is assumed to depart with a fully charged battery. Therefore, every route included in $\mathcal{E}$ satisfies
\begin{equation}
    E_{ij}^{\mathrm{fly}}
    \leq
    \left(1-\rho^{\min}\right)B^{\max},
    \qquad
    \forall (i,j)\in\mathcal{E},
    \label{eq:route_energy_feasibility}
\end{equation}
where $B^{\max}$ is the battery capacity and $\rho^{\min}$ is the prescribed minimum reserve ratio. Energy feasibility is thus verified when constructing the route set rather than optimized as a time-varying battery-control decision.

After arriving at vertiport $j$, the aircraft first undergoes a turnaround process of duration $\tau_j^{\mathrm{turn}}$ and then immediately starts charging to replenish the energy consumed during the flight. The resulting route-dependent aircraft recovery time is thus given by:
\begin{equation}
    \tau_{ij}^{\mathrm{cyc}}
    =
    \tau_{ij}^{\mathrm{fly}}
    +
    \tau_j^{\mathrm{turn}}
    +
    \tau_{ij}^{\mathrm{ch}}.
    \label{eq:cycle_time}
\end{equation}

Subsequently, its discrete recovery delay can be computed as:
\begin{equation}
    \delta_{ij}
    =
    \left\lceil
    \frac{\tau_{ij}^{\mathrm{cyc}}}{\Delta t}
    \right\rceil .
    \label{eq:recovery_delay}
\end{equation}
Hence, an aircraft dispatched at the beginning of epoch $t$ becomes dispatch-ready at vertiport $j$ at the beginning of epoch $t+\delta_{ij}$.

The quantities in Eq.~\eqref{eq:route_operation}--Eq.~\eqref{eq:recovery_delay} are
precomputed for a fixed network and aircraft configuration. The
same operational cycle applies to both passenger-carrying flights
and empty repositioning flights. Consequently, every dispatch
simultaneously changes the current passenger service and the
future spatial distribution and availability of the fleet.

\subsection{Network State and Dispatch Decisions}

At the beginning of each decision epoch, the observable network state is represented as
\begin{equation}
    S_t
    =
    \left(
    D_t,V_t,F_t
    \right),
    \label{eq:network_state}
\end{equation}
where $D_t$, $V_t$, and $F_t$ denote the passenger demand state, vertiport state, and fleet state, respectively. Specifically, $D_t$ characterizes route-level passenger demand and waiting conditions, $V_t$ describes vertiport-level operational conditions, and $F_t$ contains fleet information relevant to current dispatch availability and scheduled future aircraft recovery. Together, these heterogeneous observations constitute the network-level input to the dispatch policy. Their feature organization and learned representations are detailed in Section~\ref{subsec:temporal_encoder}.

In this formulation, network-level service scheduling is operationalized through route-level dispatch decisions. Specifically, activating an OD service $(i,j)$ corresponds to allocating one departure opportunity from vertiport $i$ to serve the passenger demand associated with route $(i,j)$ or to reposition the fleet toward vertiport $j$. Therefore, the dispatch action determines which service opportunity is activated at each decision epoch, while the resulting aircraft movement drives the subsequent evolution of passenger queues and fleet availability.

For each vertiport $i$, we define the local action space as
\begin{equation}
    \mathcal{A}_i
    =
    \{0\}\cup
    \left\{
    j\in\mathcal{V}
    \mid
    (i,j)\in\mathcal{E}
    \right\},
\label{eq:local_action_space}
\end{equation}
where action $0$ denotes no departure, while selecting $j\in\mathcal{A}_i\setminus\{0\}$ indicates that one
dispatch-ready eVTOL is dispatched from vertiport $i$ to vertiport $j$. The network-wide dispatch action is then given by:
\begin{equation}
    \boldsymbol{a}_t
    =
    \left(a_i(t)\right)_{i\in\mathcal V},
    \qquad
    a_i(t)\in\mathcal{A}_i .
    \label{eq:network_action}
\end{equation}

The corresponding departure indicator is defined as
\begin{equation}
    u_{ij}(t)
    =
    \begin{cases}
        1, & a_i(t)=j,\\
        0, & \text{otherwise},
    \end{cases}
    \qquad
    (i,j)\in\mathcal{E}.
    \label{eq:departure_indicator}
\end{equation}
Let $C_i^{\mathrm{dep}}$ denote the maximum number of
departures that vertiport $i$ can initiate within one decision
epoch. A feasible dispatch decision must satisfy
\begin{equation}
\begin{aligned}
    \sum_{j\in\mathcal{V}_i^{\mathrm{out}}}
    u_{ij}(t)
    &\leq C_i^{\mathrm{dep}},
    \\
    \sum_{j\in\mathcal{V}_i^{\mathrm{out}}}
    u_{ij}(t)
    &\leq n_i(t),
    \qquad
    \forall i\in\mathcal{V}.
\end{aligned}
\label{eq:dispatch_feasibility}
\end{equation}
In this work, we set $C_i^{\mathrm{dep}}=1$ for all $i\in\mathcal{V}$, reflecting the assumed vertiport operating resolution under which at most one departure can be initiated during each decision epoch. The first constraint limits the number of dispatched aircraft according to the vertiport departure capacity, whereas the second ensures that the number of departures does not exceed the number of dispatch-ready aircraft currently available at the vertiport.

Route selection is permitted regardless of the current passenger queue. Therefore, a departure on route $(i,j)$ is passenger-carrying when $q_{ij}(t)>0$ and represents an empty repositioning flight when $q_{ij}(t)=0$. Both types of departures follow the same route-dependent operational cycle.

\subsection{Passenger and Fleet Dynamics}

When route $(i,j)$ is selected, the number of passengers served can be expressed as:
\begin{equation}
    y_{ij}(t)
    =
    u_{ij}(t)
    \min
    \left\{
    q_{ij}(t),K
    \right\},
    \label{eq:served_passengers}
\end{equation}
where $K$ is the passenger capacity of one eVTOL. Passenger requests arriving during epoch $t$ are incorporated into the queue at the next decision epoch. Accordingly, we have
\begin{equation}
    q_{ij}(t+1)
    =
    q_{ij}(t)
    -
    y_{ij}(t)
    +
    \lambda_{ij}(t).
    \label{eq:queue_dynamics}
\end{equation}

Let $R_i(t+1)$ denote the number of aircraft that become
dispatch-ready at vertiport $i$ at the beginning of epoch
$t+1$. The aircraft recovery flow is given by
\begin{equation}
    R_i(t+1)
    =
    R_i^{\mathrm{init}}(t+1;F_0)
    +
    \sum_{k:(k,i)\in\mathcal{E}}
    u_{ki}\left(t+1-\delta_{ki}\right),
    \label{eq:aircraft_returns}
\end{equation}
where $R_i^{\mathrm{init}}(\tau;F_0)$ denotes the number of eVTOL that are non-dispatch-ready in the initial fleet state $F_0$ and are scheduled to become dispatch-ready at vertiport $i$ at the beginning of epoch $\tau$. This term captures the residual recovery processes already represented in $F_0$, including initial flight, turnaround, and charging operations. For notational convenience, we set $u_{ki}(s)=0$ for $s<0$. 

The dispatch-ready fleet therefore evolves as
\begin{equation}
    n_i(t+1)
    =
    n_i(t)
    -
    \sum_{j:(i,j)\in\mathcal{E}}
    u_{ij}(t)
    +
    R_i(t+1).
    \label{eq:fleet_dynamics}
\end{equation}

Eq.~\eqref{eq:aircraft_returns} and Eq.~\eqref{eq:fleet_dynamics} describe the aggregate consequence of the aircraft-level evolution maintained by the simulator. In particular, an aircraft dispatched on route $(i,j)$ at epoch $t$ is removed from vertiport $i$ immediately and becomes dispatch-ready at vertiport $j$ at epoch $t+\delta_{ij}$. Consequently, each dispatch decision affects both current passenger service and the future spatial distribution of the fleet.

\subsection{Network-Level Scheduling Objective}

The scheduling objective is to minimize network-wide passenger waiting. Since passengers served at the beginning of epoch $t$ do not remain in the queue during that epoch, the one-step waiting cost is defined as
\begin{equation}
    J_t
    =
    \Delta t
    \sum_{(i,j)\in\mathcal{E}}
    \left(
    q_{ij}(t)-y_{ij}(t)
    \right).
    \label{eq:waiting_cost}
\end{equation}

Let $\Pi_{\theta}$ denote the set of admissible stochastic dispatch policies satisfying the feasibility constraints in Eq.~\eqref{eq:dispatch_feasibility}. The network-level scheduling problem is formulated as
\begin{equation}
    \pi^{\star}
    \in
    \arg\min_{\pi\in\Pi_{\theta}}
    \mathbb{E}_{\pi}
    \left[
        \sum_{t=0}^{T-1}
        \gamma^{t} J_t
    \right],
    \label{eq:dispatch_objective}
\end{equation}
where the system evolves according to the passenger and fleet dynamics in Eq.~\eqref{eq:queue_dynamics}-\eqref{eq:fleet_dynamics}. The expectation is taken over the stochastic passenger arrivals and dispatch trajectories induced by policy $\pi$. The discount factor $\gamma\in(0,1]$ controls the relative importance of future passenger waiting costs. When $\gamma=1$, the objective in Eq.~\eqref{eq:dispatch_objective} reduces to the expected cumulative passenger waiting cost over the finite planning horizon.

Solving Eq.~\eqref{eq:dispatch_objective} requires balancing immediate passenger service against the delayed effects of current dispatch decisions on future fleet availability. Passenger-carrying departures directly reduce the current queues, whereas empty repositioning flights provide no immediate queue reduction but may reduce future passenger waiting by improving the spatial distribution of available eVTOLs.

\begin{figure*}[t]
    \centering
    \includegraphics[width=0.9\linewidth]{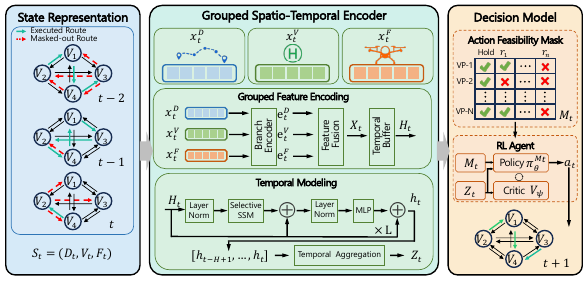}
    \caption{Overall framework of the proposed UAMCoord dispatching framework.}
    \label{fig:framework}
\end{figure*}

\section{Method}
\label{sec:method}

\subsection{Overview of UAMCoord}

The network-level scheduling problem in
Eq.~\eqref{eq:dispatch_objective} couples immediate passenger service with the delayed redistribution of eVTOL resources. A dispatch decision not only reduces the current OD backlog, but also changes when and where the dispatched aircraft becomes available again. UAMCoord addresses this intertemporal coupling by learning network-level service priorities from the joint evolution of passenger demand, vertiport operations, and fleet conditions.

As illustrated in Fig.~\ref{fig:framework}, UAMCoord consists of three main components: (1) a grouped state encoder that separately represents route-, vertiport-, and fleet-level information, (2) a selective temporal encoder that captures their joint evolution over recent observations, and (3) a feasibility-aware route activation policy that converts the learned service priorities into executable dispatch decisions. The resulting architecture preserves the distinct operational semantics of the three state components while allowing their interactions to be learned jointly for long-horizon coordination.

\subsection{Grouped Spatio-Temporal Encoder}
\label{subsec:temporal_encoder}

As defined in Eq.~\eqref{eq:network_state}, the observable network state at decision epoch $t$ is
\[
S_t=(D_t,V_t,F_t),
\]
where $D_t$, $V_t$, and $F_t$ denote the passenger demand state, vertiport state, and fleet state, respectively. These state components correspond to different operational entities and spatial granularities. Specifically, $D_t$ characterizes OD-specific passenger demand and waiting conditions at the route level, $V_t$ describes local operational conditions at the vertiport level, and $F_t$ captures network-wide fleet conditions relevant to both current dispatch availability and scheduled future aircraft recovery.

To preserve their distinct operational semantics, UAMCoord processes the three state components using separate branch-specific encoders. For each observation frame, let $\mathbf{x}_t^{D}$, $\mathbf{x}_t^{V}$, and $\mathbf{x}_t^{F}$ denote the feature blocks constructed from $D_t$, $V_t$, and $F_t$, respectively. The demand block stacks route-level features according to a fixed ordering of directed OD routes, the vertiport block organizes local features according to a fixed ordering of vertiports, and the fleet block summarizes aircraft-level operating information across the entire eVTOL fleet. The corresponding latent representations can be written as:
\begin{equation} 
\begin{aligned} 
\mathbf e_t^{D} &= \phi_D\!\left(\mathbf x_t^{D}\right),
\\
\mathbf e_t^{V} &= \phi_V\!\left(\mathbf x_t^{V}\right),
\\ 
\mathbf e_t^{F} &= \phi_F\!\left(\mathbf x_t^{F}\right), 
\end{aligned} 
\label{eq:branch_encoding} 
\end{equation}
where $\phi_D$, $\phi_V$, and $\phi_F$ are branch-specific feature encoders with independent parameters.

The three branches are intentionally processed separately because they represent different operational entities. In particular, $\mathbf x_t^{D}$ aggregates passenger and service information over directed routes, $\mathbf x_t^{V}$ aggregates local operating conditions over vertiports, and $\mathbf x_t^{F}$ summarizes individual eVTOL states into a network-level fleet representation. The separate encoders therefore preserve heterogeneous branch semantics rather than forcing the three state components to share the same feature mapping.

The encoded branches are subsequently combined into a frame-level network representation:
\begin{equation}
\mathbf X_t
=
\phi_M
\left(
\mathbf e_t^{D}
\Vert
\mathbf e_t^{V}
\Vert
\mathbf e_t^{F}
\right),
\label{eq:grouped_fusion}
\end{equation}
where $\Vert$ denotes concatenation and $\phi_M(\cdot)$ is a learnable fusion network. This operation allows the model to learn cross-component dependencies between OD demand, local vertiport resources, and network-wide fleet conditions.

We refer to this representation mechanism as topology-indexed grouped representation. The directed UAM network provides a persistent structural index for the route and vertiport features: route-related attributes retain a fixed OD identity and vertiport-related attributes retain a fixed node identity throughout training and execution. Thus, the encoder preserves network structure through grouped and consistently ordered representations, while the learned mappings capture dependencies both within and across the three semantic feature blocks. Unlike an explicit graph message-passing encoder, this formulation does not require constructing an adjacency or incidence matrix at each decision epoch.

The representation in Eq.~\eqref{eq:grouped_fusion} captures the network condition within a single observation frame. However, current dispatch decisions depend strongly on recent system evolution because passenger queues accumulate over time and previously dispatched aircraft return only after route-dependent flight, turnaround, and charging processes. To capture these delayed effects, let $\mathcal H_t=(\mathbf X_{t-H+1},\ldots,\mathbf X_t)$ denote the most recent $H$ frame representations. UAMCoord processes this history using a selective state-space temporal encoder:
\begin{equation}
\left(
\mathbf h_{t-H+1},
\ldots,
\mathbf h_t
\right)
=
\operatorname{SSM}_{\Theta}
\left(
\mathcal H_t
\right),
\label{eq:temporal_encoding}
\end{equation}
where $\operatorname{SSM}_{\Theta}(\cdot)$ denotes the Mamba-inspired selective state-space module~\cite{gu2023mamba} with parameters $\Theta$. Its causal state-space dynamics selectively retain information from previous observations while adapting the contribution of newly observed network conditions. This allows the encoder to represent both short-term demand changes and delayed fleet recovery without explicitly forecasting future states.

The final history-conditioned network representation combines the current temporal state with information accumulated over the observation window:
\begin{equation}
\mathbf Z_t
=
f_z
\left(
\mathbf h_t
\Vert
\frac{1}{H}
\sum_{\tau=t-H+1}^{t}
\mathbf h_{\tau}
\right)
\in\mathbb R^{d_f},
\label{eq:final_representation}
\end{equation}
where $f_z(\cdot)$ is a learnable projection. The current state $\mathbf h_t$ emphasizes the latest network condition, whereas the temporal mean provides a compact summary of recent system evolution. The resulting representation $\mathbf Z_t$ is shared by the proximal policy optimization (PPO) actor and critic and is learned end-to-end without an auxiliary demand- or state-prediction objective.

\subsection{Feasibility-Aware Dispatch Policy}
\label{subsec:dispatch_policy}

Given the history-conditioned network representation $\mathbf Z_t$, the actor determines a dispatch preference for each vertiport over its local action space. Recall that, for each vertiport $i\in\mathcal V$, the local action space $\mathcal A_i$ is defined in Eq.~\eqref{eq:local_action_space}, where action $0$ denotes no departure and each $j\in\mathcal A_i\setminus\{0\}$ corresponds to dispatching one eVTOL from vertiport $i$ to vertiport $j$. Since $\mathcal A_i$ contains only feasible outgoing routes, route feasibility is incorporated when constructing the local action space.

The actor network outputs a logit for each local action:
\begin{equation}
\boldsymbol{\eta}_t
=
f_\theta^\pi(\mathbf Z_t)
=
\left(\boldsymbol{\eta}_i(t)\right)_{i\in\mathcal V}
\in
\mathbb R^{\sum_{i\in\mathcal V}|\mathcal A_i|},
\label{eq:policy_logits}
\end{equation}
where $\boldsymbol{\eta}_i(t) =(\eta_{ij}(t))_{j\in\mathcal A_i}$ is the local logit vector for vertiport $i$, where $f_\theta^\pi(\cdot)$ denotes the actor output mapping parameterized by $\theta$. The logit $\eta_{ij}(t)$ scores the action of dispatching one eVTOL from $i$ to $j$ for $j\ne 0$, while $\eta_{i0}(t)$ scores the no-departure action.

Operational feasibility is further enforced through a state-dependent action mask that accounts for the current availability of dispatch-ready aircraft. For each vertiport $i$, we define
\begin{equation}
m_{ij}(t)
=
\begin{cases}
1,
& j=0,\\[1mm]
\mathbb I\!\left\{n_i(t)>0\right\},
& j\in\mathcal A_i\setminus\{0\},
\end{cases}
\label{eq:local_action_mask}
\end{equation}
where $\mathbb I\{\cdot\}$ denotes the indicator function and $j\in\mathcal A_i$. Thus, the
no-departure action is always admissible, whereas all departure actions from vertiport $i$ are masked out whenever no dispatch-ready eVTOL is available at that vertiport.

For notational convenience, define the local mask vector as
\begin{equation}
\mathbf M_i(t)
=
\left(
m_{ij}(t)
\right)_{j\in\mathcal A_i},
\label{eq:local_mask_vector}
\end{equation}
and collect all local masks into the network-wide action mask
\begin{equation}
\mathbf M_t
=
\left(
\mathbf M_i(t)
\right)_{i\in\mathcal V}.
\label{eq:network_action_mask}
\end{equation}

The masked logits $\widetilde{\eta}_{ij}(t)$ are defined as
\begin{equation}
\widetilde{\eta}_{ij}(t)
=
\begin{cases}
\eta_{ij}(t),
& m_{ij}(t)=1,\\[1mm]
-\infty,
& m_{ij}(t)=0.
\end{cases}
\label{eq:masked_policy_logits}
\end{equation}

Accordingly, the masked categorical policy for vertiport $i$ and $j\in\mathcal A_i$ can be expressed as:
\begin{equation}
\pi_{\theta,i}^{\mathbf M_i(t)}
\left(
a_i(t)=j
\mid
\mathbf Z_t
\right)
=
\frac{
\exp\!\left(
\widetilde{\eta}_{ij}(t)
\right)
}{
\displaystyle
\sum_{k\in\mathcal A_i}
\exp\!\left(
\widetilde{\eta}_{ik}(t)
\right)
}.
\label{eq:masked_dispatch_probability}
\end{equation}

For each vertiport, the local dispatch decision is sampled according to
\begin{equation}
a_i(t)
\sim
\operatorname{Categorical}
\left(
\pi_{\theta,i}^{\mathbf M_i(t)}
(\cdot\mid\mathbf Z_t)
\right),
\qquad
i\in\mathcal V.
\label{eq:local_dispatch_action}
\end{equation}
Collecting the local decisions yields the network-wide categorical dispatch
action
\begin{equation}
\mathbf a_t
=
\left(
a_i(t)
\right)_{i\in\mathcal V},
\qquad
a_i(t)\in\mathcal A_i.
\label{eq:network_dispatch_action}
\end{equation}

Because each vertiport makes a single categorical choice over its local action space, with the no-departure action included as one candidate, at most one outbound route can be selected from each origin vertiport within a decision epoch. Therefore, under the adopted operating resolution $C_i^{\mathrm{dep}}=1$, the local action construction directly enforces the per-vertiport departure-capacity constraint, while the state-dependent mask ensures that a departure can be selected only when at least one dispatch-ready eVTOL is available at the corresponding origin.

For compactly expressing the dispatch feasibility conditions,
the categorical action $\mathbf a_t$ is equivalently represented by the binary departure indicators $u_{ij}(t)$ defined in Eq.~\eqref{eq:departure_indicator}. These indicators are deterministically induced by $\mathbf a_t$ and do not constitute a separate control action. Specifically, $a_i(t)=0$ implies $u_{ij}(t)=0$ for all outgoing routes from vertiport $i$, whereas $a_i(t)=j$ implies $u_{ij}(t)=1$ and all other departure indicators from $i$ are zero. Hence, the categorical action and the binary departure indicators represent the same dispatch decision, with the latter used only to express the aircraft-availability and departure-capacity constraints in Eq.~\eqref{eq:dispatch_feasibility}.

\subsection{Policy Optimization}
\label{subsec:training}

UAMCoord is trained using PPO~\cite{schulman2017proximal}. During each rollout, the actor observes the recent network history and samples the masked network-wide dispatch action $\mathbf a_t$. The corresponding departure indicators $u_{ij}(t)$ are deterministically induced by $\mathbf a_t$, and the selected departures are applied to the simulator, which updates passenger queues, aircraft locations, charging states, and scheduled future fleet availability.

Let $\bar{w}_t^{\mathrm{post}}$ denote the mean accumulated waiting time of passengers remaining after the current service decision, with $\bar{w}_t^{\mathrm{post}}=0$ if no passenger remains. Passengers in each OD queue are served on a first-come, first-served basis. The shaped reward is defined as
\begin{equation}
r_t
=
-\kappa
\left[
\bar{w}_t^{\mathrm{post}}
+
\mu_{\mathrm e}
\sum_{(i,j)\in\mathcal E}
u_{ij}(t)\,
\mathbb{I}\!\left\{q_{ij}(t)=0\right\}
\right],
\label{eq:reward}
\end{equation}
where $\kappa>0$ scales the reward and $\mu_{\mathrm e}\geq 0$
weights the penalty for empty departures. The reward is a nonanticipative training surrogate computed from the current queues and dispatch action. Empty repositioning remains admissible when its expected future benefit outweighs the immediate penalty.

Eq.~\eqref{eq:reward} is a training surrogate rather than an exact reformulation of Eq.~\eqref{eq:dispatch_objective}. The waiting-time term penalizes persistent passenger delays, while the empty-departure term provides immediate action-level feedback for unnecessary repositioning. Empty repositioning remains admissible and may still be selected when its expected long-term reduction in passenger waiting outweighs the immediate penalty.

For PPO training, the critic shares the grouped
spatio-temporal representation $\mathbf Z_t$ with the actor
but employs a separate output network:
\begin{equation}
V_\psi(\mathbf Z_t)
=
f_\psi^V(\mathbf Z_t)
\in\mathbb R,
\label{eq:critic_value}
\end{equation}
where $\psi$ denotes the parameters of the critic output network. The critic estimates the expected discounted return
under the current policy, provides a value baseline for
advantage estimation, and is trained through value regression.

Because local dispatch decisions are sampled conditionally independently across vertiports given the encoded network history and the associated feasibility masks, the masked joint policy factorizes as
\begin{equation}
\pi_\theta^{\mathbf M_t}
\left(
\mathbf a_t\mid\mathcal H_t
\right)
=
\prod_{i\in\mathcal V}
\pi_{\theta,i}^{\mathbf M_i(t)}
\left(
a_i(t)\mid\mathbf Z_t
\right).
\label{eq:joint_policy}
\end{equation}
where $\pi_{\theta,i}^{\mathbf M_i(t)}$ denotes the local dispatch policy at vertiport $i$ masked by $\mathbf M_i(t)$, and $\mathbf M_t$ collects all local masks.

The same feasibility mask stored during rollout is used to evaluate both the current and old policies. Let $\theta_{\mathrm{old}}$ denote the policy parameters used to collect the rollout. The PPO likelihood ratio is defined as
\begin{equation}
\rho_t(\theta)
=
\frac{
\pi_\theta^{M_t}
\left(
\mathbf a_t\mid\mathcal H_t
\right)
}{
\pi_{\theta_{\mathrm{old}}}^{M_t}
\left(
\mathbf a_t\mid\mathcal H_t
\right)
},
\label{eq:ppo_ratio}
\end{equation}
and the clipped policy objective is
\begin{equation}
\mathcal L_{\mathrm{clip}}(\theta)
=
\mathbb E_t
\left[
\min
\left(
\rho_t(\theta)\widehat A_t,
\operatorname{clip}
\left(
\rho_t(\theta),
1-\epsilon_\pi,
1+\epsilon_\pi
\right)
\widehat A_t
\right)
\right],
\label{eq:ppo_clip}
\end{equation}
where $\operatorname{clip}$ truncates the likelihood ratio to $[1-\epsilon_\pi,1+\epsilon_\pi]$, $\widehat A_t$ is the generalized advantage estimate, and $\epsilon_\pi>0$ is the clipping threshold.

The actor maximizes the clipped surrogate objective, $\mathcal{L}_{\mathrm{clip}}$, while the critic is trained by minimizing a value-regression loss. An entropy bonus is incorporated to encourage policy exploration. Equivalently, the joint optimization minimizes
\begin{equation}
\mathcal L
=
-\mathcal L_{\mathrm{clip}}
+
\beta_V\mathcal L_V
-
\beta_{\mathrm{ent}}
\mathbb E_t
\left[
\operatorname{Ent}
\left[
\pi_\theta^{M_t}
(\cdot\mid\mathcal H_t)
\right]
\right],
\label{eq:ppo_total_loss}
\end{equation}
where $\mathcal L_V$ is the value-regression loss,
$\operatorname{Ent}[\cdot]$ denotes policy entropy,
$\mathbb E_t$ denotes the empirical average over rollout samples, and $\beta_V$ and $\beta_{\mathrm{ent}}$ control the value and entropy terms, respectively.

Through repeated interaction with the UAM simulator, the resulting policy learns network-level service priorities that balance immediate passenger service with the delayed spatial redistribution of limited
eVTOL resources.

\begin{table}[t]
\centering
\caption{Simulation and RL training parameters used in the main experiments.}
\label{tab:simulation_rl_parameters}
\small
\renewcommand{\arraystretch}{1.12}
\setlength{\tabcolsep}{6pt}
\begin{tabular}{lc}
\hline
Parameter & Value \\
\hline
\multicolumn{2}{c}{Environment} \\
\hline
Number of vertiports $|\mathcal{V}|$ & $3 / 5$ \\
Number of directed routes $|\mathcal{E}|$ & $6 / 20$ \\
Per-vertiport eVTOL allocation & $[3,3,3] / [4,3,3,3,2]$ \\
Initial eVTOL fleet $|\mathcal{M}|$ & $9 / 15$ \\
Passenger requests per episode $|\mathcal{P}^{req}|$ & $300 / 500$ \\
Passenger arrival window & $[0,300]$ min \\
\hline
\multicolumn{2}{c}{eVTOL specifications} \\
\hline
Passenger capacity $K$ & $4$ \\
Cruise speed $v^{\mathrm{fly}}$ & $120$ km/h \\
Battery capacity $B^{\max}$ & $60$ kWh \\
Minimum reserve ratio $\rho^{\min}$ & $0.20$ \\
Minimum reserve energy $B^{\min}$ & $12$ kWh \\
Energy consumption $e^{\mathrm{fly}}$ & $1$ kWh/km \\
Initial battery state & $50\%\text{-}70\%$ SoC \\
\hline
\multicolumn{2}{c}{RL training} \\
\hline
Learning rate & $3\times10^{-4}$ \\
Discount factor $\gamma$ & $0.99$ \\
GAE parameter $\lambda$ & $0.95$ \\
Clipping range $\epsilon$ & $0.2$ \\
Entropy coefficient & $0.02$ \\
Value loss coefficient & $0.25$ \\
Target KL & $0.03$ \\
History length $H$ & $6$ \\
Feature dimension $d_f$ & $128$ \\
Temporal hidden dimension $d_h$ & $128$ \\
Temporal layers $L_{layer}$ & $1$ \\
\hline
\end{tabular}
\end{table}

\begin{figure*}[t]
\centering
\makebox[\textwidth][c]{%
\begin{minipage}[t]{0.40\textwidth}
    \centering
    \includegraphics[width=\linewidth]{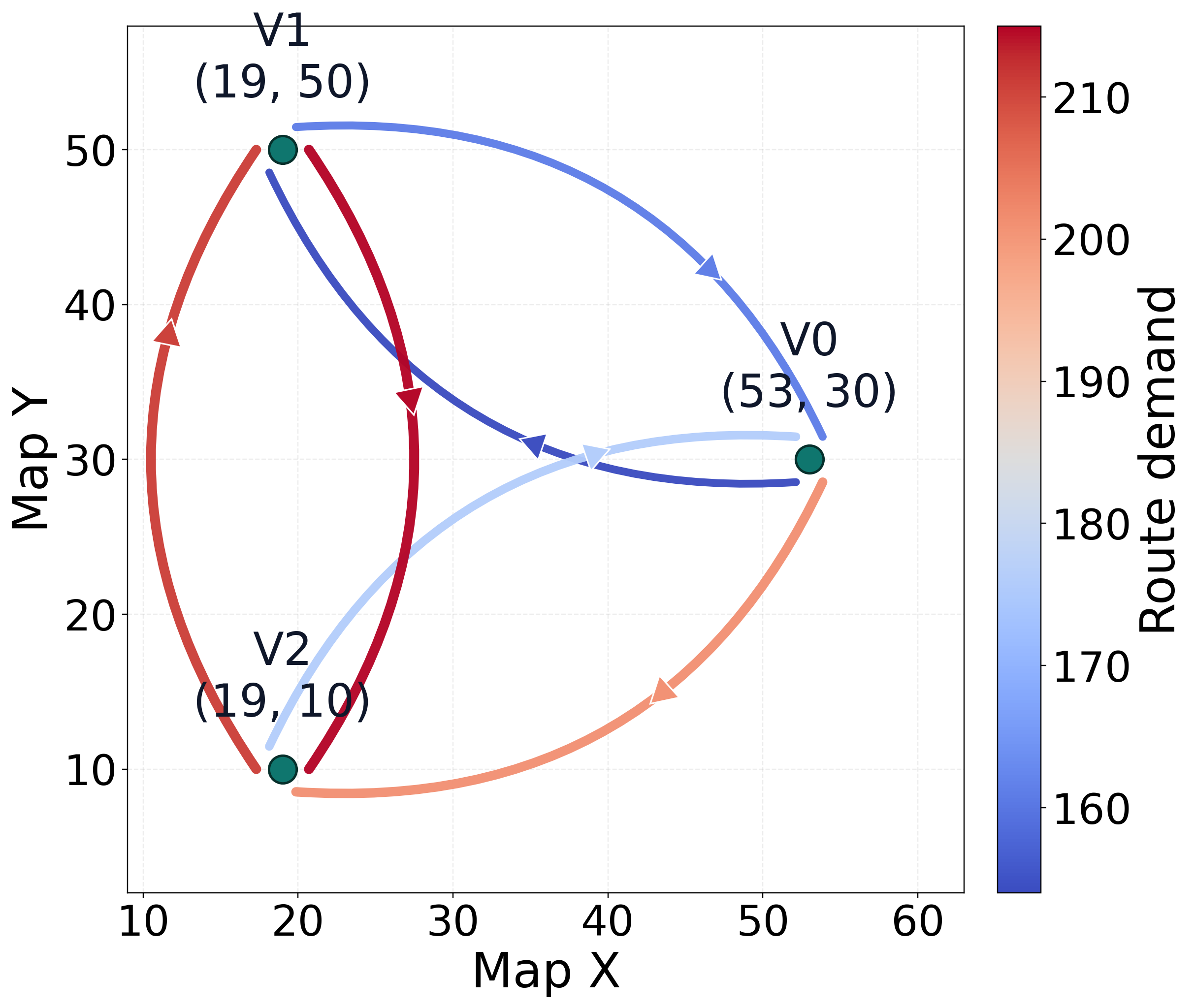}
    \vspace{1mm}
    \centerline{(a) Three-vertiport network}
\end{minipage}
\hspace{0.08\textwidth}
\begin{minipage}[t]{0.40\textwidth}
    \centering
    \includegraphics[width=\linewidth]{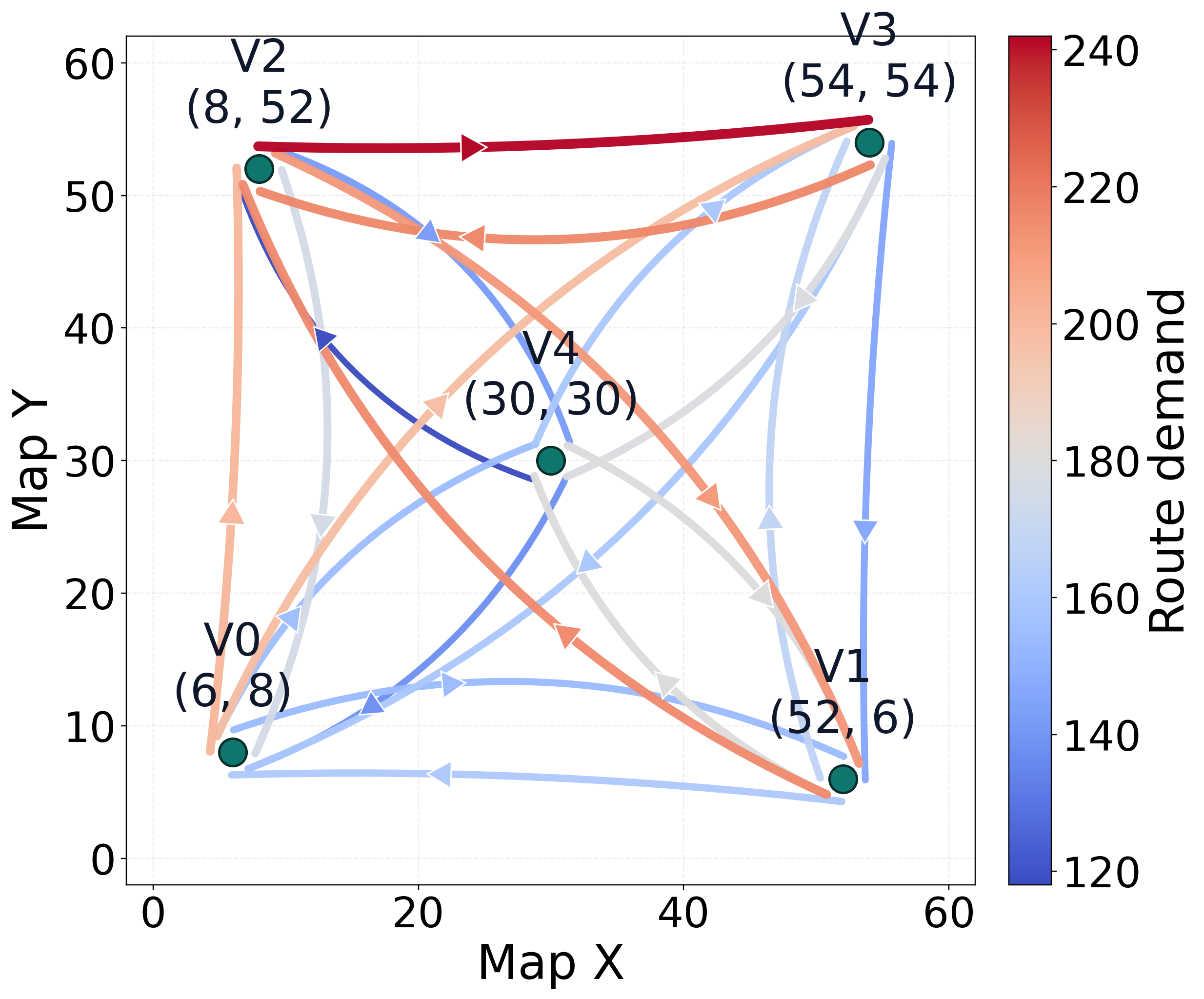}
    \vspace{1mm}
    \centerline{(b) Five-vertiport network}
\end{minipage}
}
\caption{Illustration of the three-vertiport and five-vertiport UAM route networks used in the experiments, with passenger flow volumes shown for each route. Each minor grid division represents 0.5~km, with coordinate labels shown every 10 divisions (i.e., at 5~km intervals).}
\label{fig:route_maps}
\end{figure*}

\section{Experiments}
\label{sec:experiments}

\begin{figure*}[t]
    \centering

    \includegraphics[width=0.8\linewidth]{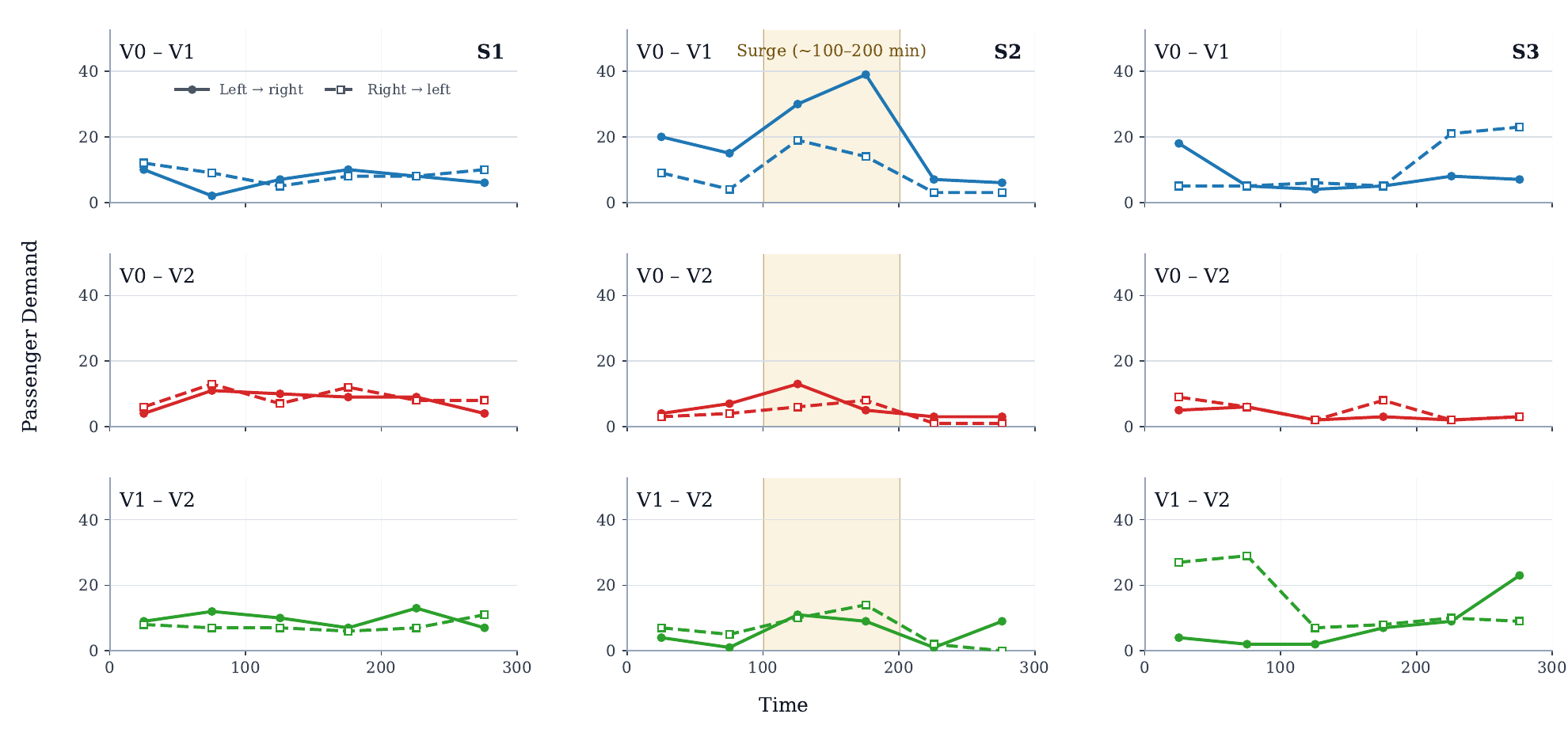}
    \caption{Designed demand scenarios (S1-S3) for evaluation: S1 features relatively stable demand over time; S2 captures temporal surges; S3 models asymmetric round-trip dynamics with imbalanced OD travel times.}
    \label{fig:route_time_heatmap}
\end{figure*}

\begin{table*}[t]
\centering
\caption{Comparison of representative dispatching methods in UAM scenarios with three and five vertiports. Results are reported as mean $\pm$ standard deviation, with the best performance for each metric in each scenario highlighted in bold. Tied best results are also bolded.}
\label{tab:model_performance_comparison}

\begin{threeparttable}
\small
\setlength{\tabcolsep}{5.0pt}
\renewcommand{\arraystretch}{1.12}

\begin{tabular}{@{}llcccc@{}}
\toprule
\multirow{2}{*}{Scenario}
& \multirow{2}{*}{Method}
& \multicolumn{3}{c}{Passenger service performance}
& \multicolumn{1}{c}{Operational efficiency} \\
\cmidrule(lr){3-5}
\cmidrule(l){6-6}
&
& \makecell{Service rate\\(\%) $\uparrow$}
& \makecell{AWT\\(min) $\downarrow$}
& \makecell{ATT\\(min) $\downarrow$}
& \makecell{Avg. pax/dep.\\$\uparrow$} \\
\midrule

\multirow{10}{*}{3-vertiport}
& \textbf{UAMCoord (Ours)}
& $\mathbf{100.00 \pm 0.00}$
& $\mathbf{12.35 \pm 3.28}$
& $\mathbf{23.58 \pm 3.20}$
& $2.73 \pm 0.09$ \\

& MLP PPO
& $\mathbf{100.00 \pm 0.00}$
& $13.23 \pm 4.24$
& $24.47 \pm 4.17$
& $2.70 \pm 0.07$ \\

& Temporal Mamba
& $\mathbf{100.00 \pm 0.00}$
& $13.97 \pm 5.32$
& $25.21 \pm 5.26$
& $2.76 \pm 0.10$ \\

& Plain PPO
& $\mathbf{100.00 \pm 0.00}$
& $14.63 \pm 6.18$
& $25.86 \pm 6.12$
& $2.73 \pm 0.08$ \\

& CapTAIN~\cite{paul2024graph}
& $\mathbf{100.00 \pm 0.00}$
& $15.50 \pm 6.08$
& $26.73 \pm 6.01$
& $2.73 \pm 0.10$ \\

& Deep-Dispatch DQN~\cite{varnousfaderani2025deepdispatch}
& $\mathbf{100.00 \pm 0.00}$
& $26.79 \pm 9.08$
& $38.02 \pm 9.06$
& $1.17 \pm 0.01$ \\

\addlinespace[2pt]

& Rule Random
& $97.71 \pm 3.33$
& $32.66 \pm 8.71$
& $43.90 \pm 8.67$
& $2.98 \pm 0.12$ \\

& Rule FCFS
& $98.22 \pm 3.19$
& $25.82 \pm 9.53$
& $37.05 \pm 9.47$
& $3.01 \pm 0.13$ \\

& Rule Greedy Queue
& $99.53 \pm 1.23$
& $23.18 \pm 7.06$
& $34.41 \pm 7.00$
& $\mathbf{3.11 \pm 0.15}$ \\

& Rule Depart-if-Any
& $99.91 \pm 0.20$
& $16.48 \pm 6.39$
& $27.72 \pm 6.32$
& $2.67 \pm 0.11$ \\

\midrule

\multirow{10}{*}{5-vertiport}
& \textbf{UAMCoord (Ours)}
& $\mathbf{100.00 \pm 0.00}$
& $\mathbf{21.28 \pm 6.79}$
& $\mathbf{33.21 \pm 6.87}$
& $2.68 \pm 0.09$ \\

& MLP PPO
& $\mathbf{100.00 \pm 0.00}$
& $30.90 \pm 4.72$
& $42.84 \pm 4.74$
& $\mathbf{2.76 \pm 0.14}$ \\

& Temporal Mamba
& $\mathbf{100.00 \pm 0.00}$
& $27.52 \pm 5.47$
& $39.45 \pm 5.53$
& $2.73 \pm 0.08$ \\

& Plain PPO
& $\mathbf{100.00 \pm 0.00}$
& $31.85 \pm 8.41$
& $43.78 \pm 8.47$
& $\mathbf{2.76 \pm 0.08}$ \\

& CapTAIN~\cite{paul2024graph}
& $\mathbf{100.00 \pm 0.00}$
& $27.06 \pm 10.02$
& $39.00 \pm 10.05$
& $1.75 \pm 0.30$ \\

& Deep-Dispatch DQN~\cite{varnousfaderani2025deepdispatch}
& $81.69 \pm 5.57$
& $195.54 \pm 19.99$
& $205.33 \pm 19.48$
& $1.58 \pm 0.21$ \\

\addlinespace[2pt]

& Rule Random
& $\mathbf{100.00 \pm 0.00}$
& $31.07 \pm 7.46$
& $43.00 \pm 7.54$
& $2.46 \pm 0.06$ \\

& Rule FCFS
& $98.11 \pm 3.99$
& $28.49 \pm 17.33$
& $40.23 \pm 16.97$
& $2.51 \pm 0.07$ \\

& Rule Greedy Queue
& $97.86 \pm 4.73$
& $26.89 \pm 20.25$
& $38.60 \pm 19.80$
& $2.52 \pm 0.07$ \\

& Rule Depart-if-Any
& $97.06 \pm 5.35$
& $29.33 \pm 21.40$
& $40.94 \pm 20.86$
& $2.54 \pm 0.06$ \\

\bottomrule
\end{tabular}

\end{threeparttable}
\end{table*}


\subsection{Experimental Setup}
We evaluate UAMCoord using a discrete-event UAM simulator that follows the system dynamics introduced in Section~\ref{sec:system}. The simulator models OD passenger queues, eVTOL locations and operating states, vertiport-level operational conditions, and the delayed recovery of aircraft undergoing flight, turnaround, and charging processes. At each decision epoch, the controller observes the network state $S_t$ and selects a vertiport-conditioned route action. The selected actions are then applied to the simulator, which updates passenger service, aircraft movements, and subsequent fleet availability.

At the beginning of each episode, the eVTOL fleet is distributed across the vertiports according to the specified initial allocation, while the initial SoC of each eVTOL is randomly sampled from $50\%$ to $70\%$ of $B^{\max}$ to introduce variability in the initial fleet condition. These aircraft are initially treated as non-dispatch-ready and undergo charging at their assigned vertiports. An aircraft enters the dispatch-ready fleet only after its battery reaches $B^{\max}$. Therefore, the randomized initial SoC affects the time at which each aircraft first becomes available for dispatch without changing the assumption that every dispatched aircraft departs with a fully charged battery. The corresponding initial charging and recovery information is incorporated into the initial fleet state $F_0$.

The UAM networks are modeled as complete directed graphs, where each ordered pair of vertiports corresponds to a candidate OD route. We consider two network scales, as illustrated in Fig.~\ref{fig:route_maps}. The first is a three-vertiport network with $|\mathcal{V}|=3$ and $|\mathcal{E}|=6$, which provides an interpretable setting for analyzing route coordination under different demand patterns. The second is a five-vertiport network with $|\mathcal{V}|=5$ and $|\mathcal{E}|=20$, which serves as the main benchmark with a larger route space, stronger demand imbalance, and increased competition for limited aircraft resources. The route-specific passenger flow volumes shown in Fig.~\ref{fig:route_maps} illustrate the spatial heterogeneity of the evaluated networks.

To evaluate UAMCoord under diverse operating conditions, we construct multiple spatio-temporal demand scenarios for both network scales. For the three-vertiport network, Fig.~\ref{fig:route_time_heatmap} illustrates three representative scenarios: S1 represents relatively stable demand, S2 captures temporal demand surges, and S3 models directional imbalance. For the five-vertiport network, multiple scenarios are similarly generated by varying the spatial and temporal demand distributions across its 20 directed routes. These scenarios assess the controller's adaptability to changing demand patterns and increasingly complex fleet coordination.

The main simulation configurations, initial fleet settings, eVTOL specifications, and PPO training parameters are summarized in Table~\ref{tab:simulation_rl_parameters}. For each evaluation instance, all compared methods use the same passenger-arrival realizations, initial fleet conditions, network configurations, aircraft parameters, and operational constraints. The randomized initial SoC protocol is applied consistently across all methods. Moreover, all approaches interact with the same simulator and follow the same system dynamics to ensure a fair comparison.

\begin{table*}[t]
\centering
\caption{Ablation study of UAMCoord in the five-vertiport UAM scenario.}
\label{tab:ablation_study}
\setlength{\tabcolsep}{6pt}
\renewcommand{\arraystretch}{1.12}
\begin{tabular}{ccccccc}
\toprule
\multicolumn{4}{c}{Architectural components} & \multicolumn{3}{c}{Performance} \\
\cmidrule(lr){1-4} \cmidrule(lr){5-7}
\shortstack{Branch\\encoding}
& \shortstack{Temporal\\encoding}
& \shortstack{Feature\\fusion}
& \shortstack{Route\\grouping}
& \shortstack{Service rate\\(\%) $\uparrow$}
& \shortstack{AWT\\(min) $\downarrow$}
& \shortstack{ATT\\(min) $\downarrow$} \\
\midrule
\xmark & \xmark & \xmark & \xmark & $\mathbf{100.00 \pm 0.00}$ & $31.85 \pm 8.41$ & $43.78 \pm 8.47$ \\
\cmark & \xmark & \xmark & \xmark & $\mathbf{100.00 \pm 0.00}$ & $30.90 \pm 4.72$ & $42.84 \pm 4.74$ \\
\cmark & \cmark & \xmark & \xmark & $\mathbf{100.00 \pm 0.00}$ & $27.52 \pm 5.47$ & $39.45 \pm 5.53$ \\
\cmark & \cmark & \cmark & \xmark & $99.27 \pm 0.94$ & $26.63 \pm 5.92$ & $38.46 \pm 5.88$ \\
\midrule
\cmark & \cmark & \cmark & \cmark & $\mathbf{100.00 \pm 0.00}$ & $\mathbf{21.28 \pm 6.79}$ & $\mathbf{33.21 \pm 6.87}$ \\
\bottomrule
\end{tabular}
\end{table*}

\subsection{Compared Methods}

We compare UAMCoord with representative rule-based dispatching policies and RL baselines. All methods are evaluated in the same simulator under identical operational constraints and feasibility checks.

\textbf{Rule Random} randomly selects a feasible route for dispatching whenever an eVTOL is available. This baseline reflects non-coordinated dispatching without demand awareness.

\textbf{Rule FCFS} serves passenger requests according to their arrival order among feasible routes. It represents a simple first-come-first served operational policy.

\textbf{Rule Greedy Queue} selects the feasible route with the largest current passenger queue. This baseline prioritizes instantaneous demand but does not explicitly account for future fleet redistribution.

\textbf{Rule Depart-if-Any} dispatches an available eVTOL as long as there are waiting passengers on any feasible route. This greedy policy emphasizes immediate service and short-term passenger waiting reduction.

\textbf{Plain PPO} is a standard PPO baseline trained with the same reward function as UAMCoord, using flat state observations without the proposed route-level representation.

\textbf{MLP PPO} uses a multilayer perceptron policy network to encode system states and make dispatching decisions, serving as a stronger neural PPO baseline.

\textbf{Temporal Mamba} incorporates temporal sequence modeling into the PPO framework to capture historical demand and fleet dynamics.

\textbf{CapTAIN}~\cite{paul2024graph} models the vertiport network with graph-based representations for RL-based dispatching.

\textbf{Deep-Dispatch DQN}~\cite{varnousfaderani2025deepdispatch} is a DQN-based eVTOL dispatching baseline adapted from prior work.

\textbf{UAMCoord} is the proposed method, which combines route-level transportation representation, temporal modeling, infrastructure-assisted coordination, and feasibility-aware policy execution.

\subsection{Evaluation Metrics}

We evaluate each dispatching method using four metrics: service rate, average waiting time, average total travel time, and average passengers per departure. Let $\mathcal{P}^{\mathrm{req}}$ denote the set of passenger requests generated during an evaluation episode, and let $\mathcal{P}^{\mathrm{ser}} \subseteq \mathcal{P}^{\mathrm{req}}$ denote the subset served by passenger-carrying departures. For each $p \in \mathcal{P}^{\mathrm{ser}}$, let $t_p^{a}$, $t_p^{b}$, and $t_p^{d}$ denote the request arrival, boarding, and destination arrival times, respectively.

The \textbf{service rate} is defined as
\begin{equation}
\mathrm{SR}
=
\frac{|\mathcal{P}^{\mathrm{ser}}|}
{|\mathcal{P}^{\mathrm{req}}|}
\times 100\%.
\label{eq:service_rate}
\end{equation}

The \textbf{average waiting time} and \textbf{average total travel time} are defined as
\begin{equation}
\mathrm{AWT}
=
\frac{1}{|\mathcal{P}^{\mathrm{ser}}|}
\sum_{p \in \mathcal{P}^{\mathrm{ser}}}
\left(t_p^{b}-t_p^{a}\right),
\label{eq:average_waiting_time}
\end{equation}
and
\begin{equation}
\mathrm{ATT}
=
\frac{1}{|\mathcal{P}^{\mathrm{ser}}|}
\sum_{p \in \mathcal{P}^{\mathrm{ser}}}
\left(t_p^{d}-t_p^{a}\right),
\label{eq:average_travel_time}
\end{equation}
respectively. Since both metrics are computed over served passengers, they are interpreted jointly with $\mathrm{SR}$.

To measure departure-level occupancy efficiency, the \textbf{average passengers per departure} is defined as
\begin{equation}
\mathrm{APD}
=
\frac{
\displaystyle
\sum_{t=0}^{T-1}
\sum_{(i,j)\in\mathcal{E}}
y_{ij}(t)
}{
\displaystyle
\sum_{t=0}^{T-1}
\sum_{(i,j)\in\mathcal{E}}
u_{ij}(t)
}.
\label{eq:average_passengers_departure}
\end{equation}
The denominator includes both passenger-carrying and empty repositioning departures. Thus, a higher $\mathrm{APD}$ indicates greater average occupancy, but it should be considered together with the delay metrics because consolidating passengers before departure may increase waiting time.

\begin{figure*}[t]
	\centering
	\includegraphics[width=0.5\linewidth]{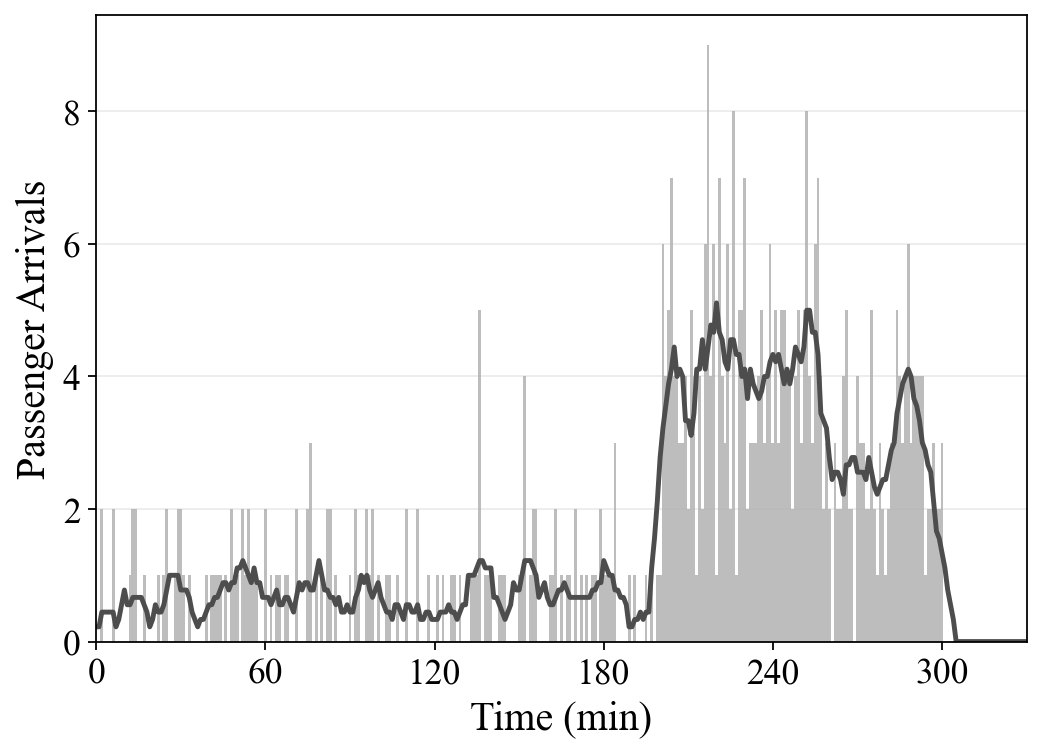}
	\caption{Temporal passenger-arrival profile used in the dispatch strategy analysis, featuring a simulated peak-period demand surge.}
	\label{fig:passenger_arrivals}
\end{figure*}

\begin{figure*}[t]
	\centering
	\includegraphics[width=0.5\linewidth]{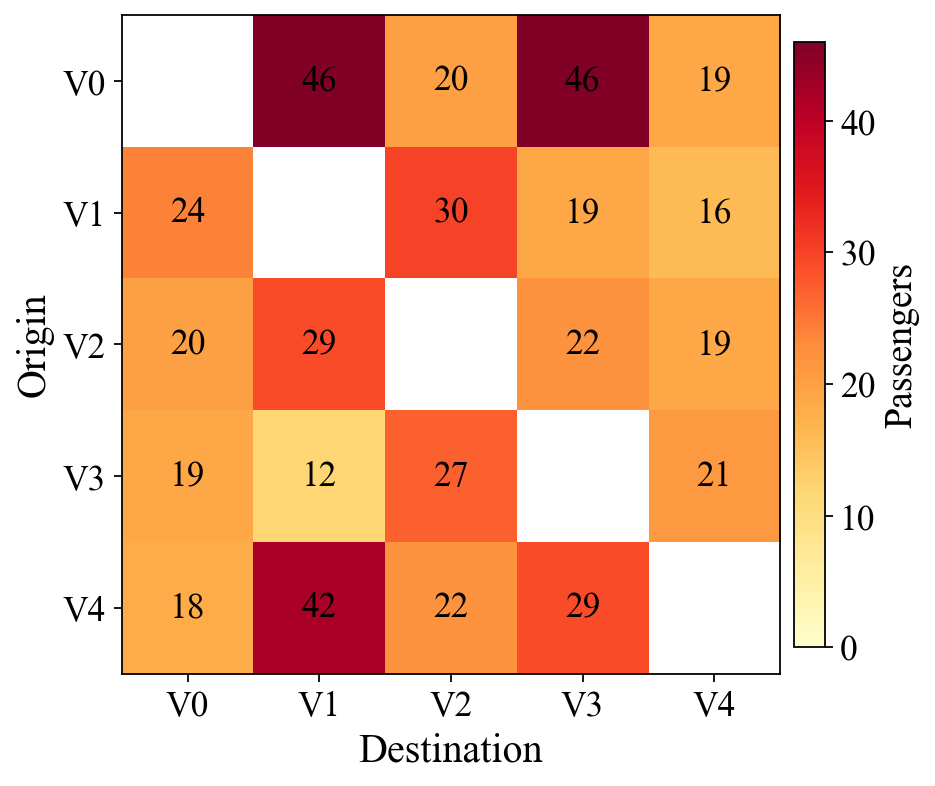}
	\caption{Spatial distribution of OD passenger demand across vertiport pairs.}
	\label{fig:od_distribution}
\end{figure*}

\begin{figure*}[t]
	\centering
	\includegraphics[width=0.8\linewidth]{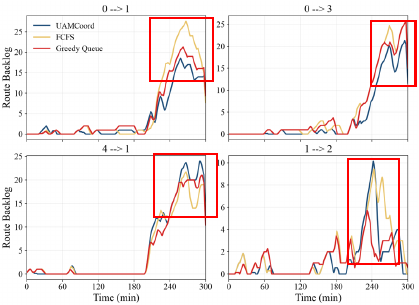}
	\caption{Temporal evolution of route-level passenger backlogs under different policies.}
	\label{fig:route_backlogs}
\end{figure*}

\subsection{Performance Comparison}
\label{sec:performance_comparison}

We compare UAMCoord with representative rule-based heuristics and learning-based dispatching methods in the three- and five-vertiport scenarios. The five-vertiport scenario contains 20 directed OD routes and introduces denser coupling among passenger demand, aircraft availability, and vertiport-level departure constraints. The two scenarios therefore evaluate both dispatching performance in a relatively small network and coordination capability under increased network complexity.

Table~\ref{tab:model_performance_comparison} summarizes the comparison results. UAMCoord achieves the lowest AWT and ATT in both scenarios while maintaining a 100\% service rate. In the three-vertiport scenario, UAMCoord obtains an AWT of 12.35 min and an ATT of 23.58 min. Compared with MLP PPO, which achieves the lowest AWT among the learning-based baselines, UAMCoord reduces AWT by 0.88 min, corresponding to an improvement of 6.7\%. Among the rule-based methods, Rule Depart-if-Any achieves the lowest AWT at 16.48 min with a service rate of 99.91\%. UAMCoord reduces its AWT by 4.13 min, corresponding to an improvement of 25.1\%, while increasing the service rate to 100

The advantage of UAMCoord becomes more pronounced in the five-vertiport scenario. UAMCoord achieves an AWT of 21.28 min and an ATT of 33.21 min while continuing to serve all passengers. CapTAIN provides the lowest AWT among the learning-based baselines with complete service coverage at 27.06 min. UAMCoord reduces this value by 5.78 min, yielding an improvement of 21.4\%. Its AWT reductions relative to Temporal Mamba and MLP PPO are 6.24 min and 9.62 min, respectively. Deep-Dispatch DQN exhibits a substantial performance degradation in this larger network, with its service rate decreasing to 81.69\% and its AWT increasing to 195.54 min. Among the rule-based methods, Rule Greedy Queue achieves the lowest AWT at 26.89 min but serves only 97.86\% of passengers. Rule Random maintains a 100\% service rate, but its AWT reaches 31.07 min. These results demonstrate that UAMCoord reduces passenger delay without sacrificing service coverage.

UAMCoord does not achieve its delay reduction by simply maximizing the average number of passengers per departure. Its average passenger loads are 2.73 and 2.68 in the three- and five-vertiport scenarios, respectively. Although Rule Greedy Queue achieves a higher value of 3.11 in the three-vertiport scenario, its AWT increases to 23.18 min. Similarly, MLP PPO and Plain PPO achieve 2.76 passengers per departure in the five-vertiport scenario but incur considerably longer waiting times. These results indicate that maximizing passenger load alone does not guarantee better passenger service. UAMCoord instead achieves a more favorable balance among service coverage, passenger delay, and departure utilization.

Overall, the results are consistent with the design motivation of route-level coordination. By explicitly representing candidate OD services and modeling route competition and delayed fleet redistribution, UAMCoord considers both immediate passenger demand and the effect of current dispatches on future aircraft availability. The larger performance margin in the five-vertiport scenario further suggests that this route-centric spatiotemporal coordination becomes increasingly beneficial as route interactions and fleet dependencies grow.

\subsection{Ablation Study}

To evaluate the contribution of the architectural components in UAMCoord, we conduct an ablation study on the five-vertiport UAM network. Starting from a base PPO configuration, branch encoding, temporal encoding, feature fusion, and route grouping are progressively introduced. All configurations are evaluated using the same simulator settings, training protocol, and feasibility constraints. The results are reported in Table~\ref{tab:ablation_study}.

The base configuration directly processes the flattened network state and achieves an AWT of $31.85$ min and an ATT of $43.78$ min. Introducing branch encoding allows the passenger demand, vertiport, and fleet feature blocks to be represented
separately, reducing AWT to $30.90$ min and ATT to $42.84$ min. Adding the temporal encoder provides a larger improvement, with AWT and ATT decreasing to $27.52$ min and $39.45$ min, respectively. This result indicates that recent system evolution
is useful for capturing time-varying passenger demand and delayed fleet recovery.

Feature fusion further reduces AWT to $26.63$ min and ATT to $38.46$ min by enabling interactions among the demand, vertiport, and fleet representations. Although this configuration improves both delay metrics, its service rate is $99.27\%$. After route grouping is incorporated, the complete UAMCoord model restores the service rate to $100.00\%$ and achieves the lowest AWT of $21.28$ min and ATT of $33.21$ min. Compared with the configuration without route grouping, the complete model reduces AWT by $5.35$ min and ATT by $5.25$ min, indicating that organizing route-level features according to their OD identities provides additional benefits for aligningnetwork-state representations with route-level dispatch actions.

Overall, the results show progressive performance improvements as the architectural components are introduced. Branch and temporal encoding improve the representation of heterogeneous and time-varying network conditions, feature fusion captures
cross-component dependencies, and route grouping further strengthens route-level coordination. Their complete combination provides the best overall passenger-service performance in the evaluated five-vertiport scenario.

\subsection{Strategy Analysis}
Beyond aggregate performance, we analyze the dispatching behavior of different methods from a route-level coordination perspective. The main challenge is to jointly determine \emph{where} limited eVTOLs should be allocated and \emph{when} they should be dispatched, since each departure serves the current demand while also changing the future spatial distribution of the fleet. As shown in Fig.~\ref{fig:passenger_arrivals} and~\ref{fig:od_distribution}, the experimental demand is highly non-uniform in both time and space, creating strong competition for limited service capacity.

Fig.~\ref{fig:route_backlogs} compares the temporal evolution of passenger backlogs under UAMCoord, FCFS, and Greedy Queue. During the low-demand period, all methods maintain small backlogs. After approximately 200 minutes, demand increases sharply and becomes spatially imbalanced, with routes $0\!\rightarrow\!1$, $0\!\rightarrow\!3$, and $4\!\rightarrow\!1$ experiencing substantially greater pressure than route $1\!\rightarrow\!2$.

FCFS serves passengers according to arrival order without explicitly considering spatial demand imbalance, while Greedy Queue mainly reacts to the largest instantaneous backlog and may overlook the subsequent redistribution of eVTOLs. Consequently, both methods exhibit pronounced congestion on several high-pressure routes. In contrast, UAMCoord suppresses backlog growth more effectively on routes $0\!\rightarrow\!1$ and $0\!\rightarrow\!3$, indicating that it can prioritize the OD routes where additional service capacity provides greater system-level congestion relief.

UAMCoord does not necessarily achieve the lowest backlog on every route at every time step. For example, part of the demand on route $4\!\rightarrow\!1$ may be temporarily deferred while more critical routes are served. This reflects a network-level resource trade-off rather than a policy failure. Overall, UAMCoord improves system performance by coordinating route selection and departure timing according to spatially heterogeneous demand, thereby preventing localized demand surges from developing into more severe network-wide congestion.


\section{Conclusion}
\label{sec:conclusion}
In this work, we developed an infrastructure-assisted, route-level coordination framework for network-wide eVTOL dispatching in urban air mobility (UAM) systems. We formulated the dispatching problem as a constrained sequential decision-making task that captures key operational characteristics of UAM, including limited vertiport resources, delayed aircraft availability, charging requirements, route-feasibility constraints, and spatiotemporal demand--supply imbalances. To address these challenges, UAMCoord constructs route-aligned spatiotemporal representations from cooperative infrastructure and fleet observations, preserves origin--destination (OD)-specific contextual information through temporal sequence modeling, and combines feasibility-aware action masking with resource-constrained allocation to produce executable dispatching decisions.

Experiments across multiple transportation scenarios demonstrate that UAMCoord outperforms representative learning-based and rule-based baselines in passenger-service efficiency, fleet utilization, tail-delay mitigation, and operational robustness. Future work will extend the framework to account for delayed or incomplete infrastructure observations, energy-aware battery management, more detailed vertiport resource constraints, and large-scale validation using real-world UAM demand and vertiport datasets.


\bibliographystyle{IEEEtran}
\bibliography{ref}

\end{document}